\documentclass[12pt]{article}

\usepackage{amsmath,amssymb,bm}
\usepackage{graphicx}
\usepackage{booktabs}
\usepackage{multirow}
\usepackage{xcolor}
\usepackage{subcaption}

\usepackage{geometry}
\usepackage{setspace}
\usepackage{indentfirst}

\usepackage{caption}
\usepackage{algorithm}
\usepackage{algorithmic}

\usepackage{cite}

\usepackage[colorlinks=true,
            linkcolor=blue,
            citecolor=blue,
            urlcolor=blue]{hyperref}

\usepackage{etoolbox}
\makeatletter
\patchcmd{\subsubsection}{\normalfont\itshape}{\normalfont}{}{}
\makeatother

\title{Classical-Quantum Hybrid Support Vector Regression Based on Quantum Regression Loss Function}

\author{
Lu An$^{1}$, Yuan-Hong Tao$^{1,*}$,  Li Xu$^{2}$, Peng-Fei Ma$^{1}$, 
Shao-Ming Fei$^{3}$
}

\date{}

\begin{document}

\maketitle

\noindent
$^{1}$  School of Science, Zhejiang University of Science and Technology, Hangzhou 310023, China\\
$^{2}$ College of Science, China University of Petroleum (East China), Qingdao 266580, China\\
$^{3}$ School of Mathematical Sciences, Capital Normal University, Beijing 100048, China\\

\vspace{0.3cm}

$^{*}$ Corresponding author: taoyuanhong12@126.com

\begin{abstract}
Kernel functions play a core role in support vector regression (SVR), directly affecting the feature representation and prediction performance of regression models. 
To improve SVR performance, this paper proposes a quantum regression loss function (QRL), which trains quantum kernels by aligning distances between samples in the quantum state space with continuous label differences, and incorporates the trained quantum kernels into classical SVR for regression modeling. Furthermore, we propose a classical–quantum hybrid support vector regression model (CQH-SVR), in which quantum circuits are used to compute relevant computational terms in the SVR dual optimization problem, while classical optimizers are employed to solve the dual problem. Experimental results on the financial market dataset, NASA Airfoil Self-Noise dataset, and California Housing dataset demonstrate that the proposed two methods achieve prediction performance comparable to classical kernel SVR models and outperform classical kernel SVR on some datasets, validating their effectiveness in regression tasks.

\end{abstract}

\section{Introduction}

Regression tasks aim to learn the mapping relationship between input variables and continuous outputs from observed samples, which are among the most fundamental and widely applied problems in machine learning. A long-standing core challenge in regression research is to obtain models with excellent generalization ability under the constraint of limited samples. Support vector regression (SVR) \cite{r1}, leveraging kernel methods, seeks a smooth regression hyperplane that can well fit the data distribution in a high-dimensional feature space, thereby achieving robust prediction with strong generalization performance. This approach has been extensively employed in fields such as nonlinear regression, time series prediction, and complex system modeling, owing to its inherent robustness against overfitting and adaptability to nonlinear scenarios.

With the continuous growth of the scale and dimension of regression data, SVR faces significant bottlenecks in terms of computational resources and efficiency, an inevitable limitation of classical machine learning models \cite{r2}. Against this backdrop, the interdisciplinary research between quantum computing and machine learning, known as quantum machine learning (QML) \cite{r3,r4,r5}, has emerged as a promising and rapidly developing research frontier. By designing machine learning models executable on quantum devices, researchers aim to exploit the unique properties of quantum computing, such as quantum parallelism and entanglement, to achieve efficient processing of large-scale data and accurate extraction of underlying patterns, which are challenging for classical counterparts.

Among various QML approaches, quantum support vector machines (QSVM) have been widely studied, covering both classification and regression tasks. The least-squares quantum support vector machine (LS-QSVM), proposed by Rebentrost et al. \cite{r6}, utilizes the HHL algorithm to efficiently solve linear systems, marking the first theoretical demonstration of potential exponential speedup for QSVM an advantage subsequently verified by experiments \cite{r7}. A key insight of the HHL algorithm lies in loading training samples into quantum states and leveraging quantum superposition and interference to enable parallel solution of linear systems. However, Least-squares quantum support vector machines face practical challenges in efficiently loading classical data and preparing global quantum superposition states.

To circumvent these obstacles, Schuldet al. \cite{r8} and Havlicek et al. \cite{r9} proposed an alternative paradigm: embedding classical data into a high-dimensional Hilbert space via quantum feature maps, thus avoiding the direct preparation of complex superposition states. Building on this idea, QSVMs based on quantum kernel estimation (QKE) \cite{r10,r11,r12} have garnered extensive attention. This method constructs a kernel matrix through the inner product of quantum states and completes the learning process in the high-dimensional quantum feature space with the aid of classical solvers. Previous studies \cite{r13,r14} have demonstrated that QKE has the potential to outperform classical kernel methods in enhancing model performance, particularly for data with complex nonlinear structures that are difficult to characterize in classical feature spaces.

In addition to QKE-based approaches, variational quantum algorithms (VQA) \cite{r15,r16} constitute another important branch of QSVM research, though existing studies have primarily focused on quantum support vector classifiers. VQA utilize parameterized quantum circuits (PQC) to map data into quantum states, learn the mapping relationship between inputs and outputs by optimizing circuit parameters, and obtain prediction results through quantum state measurements. Compared with fixed quantum kernel methods, VQA can adaptively characterize the complex relationship between inputs and outputs in the high-dimensional quantum state space by adjusting PQC parameters, offering greater flexibility in modeling nonlinear systems. Leveraging this advantage, we firstly apply variational quantum algorithms to quantum support vector regression (QSVR), and combine it with QKE to construct a classical-quantum hybrid support vector regression (CQH-SVR) algorithm, aiming to achieve efficient quantum feature learning and accurate prediction for regression tasks.

Both QKE and VQA rely on quantum feature maps to transform classical data into quantum states and process them in the quantum state space. By selecting an appropriate quantum feature map, data with complex distributions in the classical feature space can be more effectively represented in the quantum state space, facilitating the model to find the optimal fitting function (for regression tasks) or decision boundary (for classification tasks). Existing parameter training methods for quantum circuits are mainly designed for classification tasks, whose core idea is to map samples from different classes into quantum state regions distributed along approximately orthogonal directions in the quantum state space, thereby enhancing inter-class separability \cite{r29}.

However, regression tasks involve continuous label structures, making it difficult to directly generalize the aforementioned strategies based on discrete class separation. Furthermore, distance metric losses transplanted from classification tasks \cite{r33,r34,r35} (e.g., N-pair loss, Triplet loss) only rely on boundary constraints and fails to reflect the geometric structure of the continuous label space, leading to ambiguous optimization directions for regression models. Although Zhou et al. \cite{r14} first introduced QKE into QSVR research \cite{r14,r18,r19,r20} and trained quantum feature maps with variational parameters via quantum kernel alignment, the nested optimization of outer variational parameters and inner SVR solution brings higher computational complexity and optimization difficulty. To address these issues, we propose a quantum regression loss (QRL) function specifically for training quantum feature map parameters in regression tasks. Based on the trained quantum feature map, we construct a quantum kernel as a subroutine and embed it into both classical SVR and CQH-SVR models to build regression prediction functions.

To validate the effectiveness of the proposed QRL + SVR and QRL + CQH-SVR models, regression experiments are conducted on three real-world datasets: the financial market dataset \cite{r25}, the NASA Airfoil Self-Noise dataset \cite{r26}, and the California Housing dataset \cite{Pace}. The QRL + SVR model is evaluated on all three datasets, while the QRL + CQH-SVR model is validated on the financial market dataset and the NASA Airfoil Self-Noise dataset. The experimental results demonstrate that: (1) the SVR model based on QRL-trained quantum kernels achieves better prediction performance than classical kernel-based SVR models across all three datasets; (2) the CQH-SVR model based on QRL-trained quantum kernels achieves higher prediction accuracy than classical kernel methods on the NASA dataset, while its prediction accuracy on the financial dataset is slightly lower than that of the RBF and Polynomial kernels but still superior to the Linear kernel. Overall, the experimental results validate the effectiveness of the proposed quantum regression loss function and demonstrate the potential of the QRL + SVR and QRL + CQH-SVR models for regression tasks.

This paper is organized as follows.
Section~\ref{sec:Preparation} briefly reviews the theoretical foundation of least-squares support vector regression (LS-SVR), introduces the quantum kernel estimation method and the quantum feature mapping framework adopted in this work, and outlines the basic principle of variational quantum algorithms. Section~\ref{sec:Algorithm} presents the proposed quantum regression framework in detail. Specifically, a quantum regression loss function is designed to train the quantum kernel via quantum representation learning, and a classical–quantum hybrid support vector regression (CQH-SVR) algorithm is further developed based on the trained kernel. Section~\ref{sec:experiments} reports numerical experiments on three real-world datasets using the Qiskit statevector simulator. The effectiveness of the proposed methods is validated and compared with classical kernel-based SVR models, with comprehensive performance analysis provided. Finally, Section~\ref{sec:Conclusion} concludes this work and discusses potential directions for future research.

\section{Theoretical Preparation}
\label{sec:Preparation}

As the theoretical preparation for the algorithms proposed in this paper, this chapter systematically combs the main theories of the least squares support vector regressor, quantum kernel estimation method, and variational quantum algorithm, and reveals the intrinsic connections among the three.
\subsection{Least Squares Support Vector Regressor}
The least squares support vector regressor (LS-SVR) \cite{r50} aims to find a function $f(x)$ representing a hyperplane in the feature space, which can perform accurate continuous-value prediction on the given training data. It adopts the squared loss metric as the regression error and introduces $L_2$ regularization for the error terms of all samples, resulting in a more concise structure of the optimization problem.

Given the training samples $T = \{(x_i, y_i) \mid x_i \in \mathbb{R}^n, y_i \in \mathbb{R}, i=1,\cdots,M\}$, where $M$ is the number of samples, $n$ is the dimension of the sample feature space, $x_i$ is the feature of the $i$-th sample, and $y_i$ is the corresponding label value. LS-SVR maps the original data $x_i$ to the vector $\phi(x_i)$ in a new feature space $F$ through a nonlinear mapping $\phi: \mathbb{R}^n \rightarrow F$. The following regression function is considered in the feature space:
\begin{equation}
f(x) = \omega^T \phi(x) + b,
\end{equation}
where $\omega$ is the normal vector of the hyperplane and $b$ is the bias term. We hope that $f(x)$ can minimize the fitting error while maintaining as much smoothnes as possible (i.e., low model complexity). To this end, the LS-SVR model establishes the following optimization problem:
\begin{equation}
\begin{gathered}
\min_{\omega, b, \eta}  \,\,\, \frac{1}{2} \|\omega\|^2 + \frac{\gamma}{2} \sum_{i=1}^M \eta_i^2 ,\\
\text{s.t.}\quad y_i - (\omega^T \phi(x_i) + b) = \eta_i,\ i=1,2,\cdots,M.
\end{gathered}
\label{eq:svr_primal}
\end{equation}
where $\gamma$ is the penalty parameter, which is used to control the trade-off between the penalty degree of errors and the model complexity, and $\eta_i$ is the prediction error of the $i$-th sample.

When the dimension of the feature space is high, directly tackling the problem in the original optimization space will face the difficulty of a significant increase in computational complexity. The key technique to overcome this difficulty is to convert the aforementioned original problem Eq.~\eqref{eq:svr_primal} into the following dual convex optimization problem through the method of Lagrange multipliers:
\begin{equation}
\begin{gathered}
\max_{\alpha}  \,\,\,  -\frac{1}{2} \sum_{i=1}^M \sum_{j=1}^M \alpha_i \alpha_j \left( K(x_i, x_j) + \frac{\delta_{ij}}{\gamma} \right) + \sum_{i=1}^M \alpha_i y_i ,\\
\text{s.t.}\quad \sum_{i=1}^M \alpha_i = 0,
\end{gathered}
\label{eq:svr_dual}
\end{equation}
where $\alpha_i$ is the Lagrange multiplier, $K(x_i, x_j) = \phi(x_i)^T \phi(x_j)$ is the kernel function, $\delta_{ij}$ is the Kronecker function. The final prediction function can be expressed as a linear combination of kernel functions as follows:
\begin{equation}
f(x) = \sum_{i=1}^M \alpha_i K(x_i, x) + b.
\end{equation}

In the support vector regression (SVR) model, the introduction of kernel methods can effectively expand the nonlinear expression ability of the model. However, traditional kernel methods still have two limitations: first, the computational and storage complexity of the kernel matrix grows cubically with the sample size $\mathcal{O}(M^3)$, making it difficult to handle large-scale data; second, the selection of kernel functions lacks unified theoretical guidance, has strong task dependence, and improper selection can easily lead to performance degradation. To overcome the above bottlenecks, the quantum support vector regressor (QSVR) proposed in recent years introduces the quantum kernel estimation \cite{r14,r18,r19} method, which is expected to reduce computational overhead and improve model efficiency while maintaining the expression ability of kernel methods. The next section will systematically introduce the quantum kernel estimation method.

\subsection{Quantum Kernel Estimation (QKE)}

Quantum Kernel Estimation (QKE) \cite{r10,r11,r12} is a technique that utilizes quantum computing resources to evaluate data similarity. By leveraging the exponentially dimensional Hilbert space corresponding to quantum systems, this method embeds classical data into a high-dimensional quantum state space through quantum feature maps, thereby providing richer representation capabilities for characterizing complex data correlations. Quantum kernel estimation usually includes two main steps: first, encoding classical data into quantum states through quantum feature maps; second, measuring and statistics the inner product between quantum states using quantum circuits to obtain the quantum kernel function value.

First, in quantum machine learning, we use a quantum feature map $\psi$ to nonlinearly map $n$-dimensional original data $x \in X$ into a $2^n$-dimensional quantum state $|\psi(x)\rangle = U(x)|0\rangle^{\otimes n}$, where $U(x)$ is a parameterized quantum circuit uniquely determined by the features of $x$, and $|\psi(x)\rangle$ is a quantum state in the exponential Hilbert space $\mathcal{H}$. In more general cases, especially when considering noise or statistical mixtures, density operators can be used to describe quantum states. That is, the quantum state on $\mathcal{H}$ can be expressed as: 
\begin{equation}
\rho(x) = |\psi(x)\rangle\langle\psi(x)|.
\end{equation}
To date, the quantum kernel is commonly defined as the fidelity of two quantum states, i.e., $K(x_i, x_j) = |\langle \psi(x_i) | \psi(x_j) \rangle|^2$. Therefore, the structure of the quantum kernel function depends on the selected quantum feature map $\psi$.

The goal of quantum kernel estimation is to obtain each element of the quantum kernel matrix, i.e., to estimate the fidelity relationship between quantum states corresponding to different samples. Since the fidelity between quantum states cannot be read directly as an observable quantity, its value usually needs to be statistically estimated through quantum measurement and repeated sampling. The Swap test \cite{r30,r31} is a quantum subroutine that uses a controlled-Swap gate to estimate the fidelity of two quantum states. This method introduces an auxiliary qubit, combines controlled-Swap operations, Hadamard gates, and CNOT gates, and measures the auxiliary qubit to indirectly obtain the squared modulus of the inner product of quantum states. Specifically, in the Swap test, the probability $P(0)$ that the auxiliary qubit is measured in the $|0\rangle$ state satisfies the following relationship with the inner product of the quantum states:
\begin{equation}
P(0) = \frac{1 + |\langle \psi(x_i) | \psi(x_j) \rangle|^2}{2},
\end{equation}
Thus, the value of the quantum kernel function can be statistically estimated through repeated measurements.

\begin{figure}[!t]
    \centering
    \includegraphics[width=0.6\textwidth]{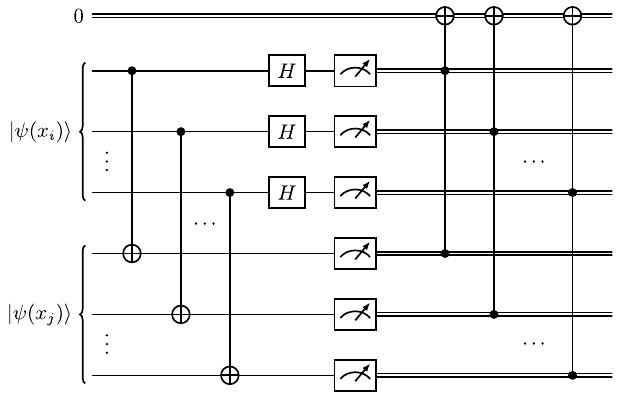}
    \caption{Bell-basis circuit for computing the quantum kernel
$K(x_i,x_j)=|\langle\psi(x_i,\theta)|\psi(x_j,\theta)\rangle|^2$.
The quantum kernel value is obtained from the probability difference
$P(0)-P(1)$ of the output classical bit.}
    \label{fig:1}
\end{figure}

On this basis, Lukasz Cincio et al. \cite{r31} proposed schemes to optimize the Swap test circuit, including two variants: the $\text{Ancilla-Based}$ algorithm and the $\text{Bell-Basis}$ algorithm. The former retains the structure of auxiliary qubit measurement but reduces the number of required quantum gates to 4 CNOT gates and 4 single-qubit gates; the latter further eliminates the dependence on auxiliary qubits, only using $\text{Hadamard}$ gates and $\text{CNOT}$ gates, combined with classical post-processing to achieve constant circuit depth, thereby improving resource efficiency in quantum state fidelity estimation. In this paper, the $\text{Bell-Basis}$ algorithm is adopted for all content related to the calculation of quantum kernel functions, and the specific circuit of this algorithm is shown in Fig.~\ref{fig:1}.

\subsection{Variational Quantum Algorithm (VQA)}

\begin{figure}[tb]
    \centering
    \includegraphics[width=0.75\columnwidth]{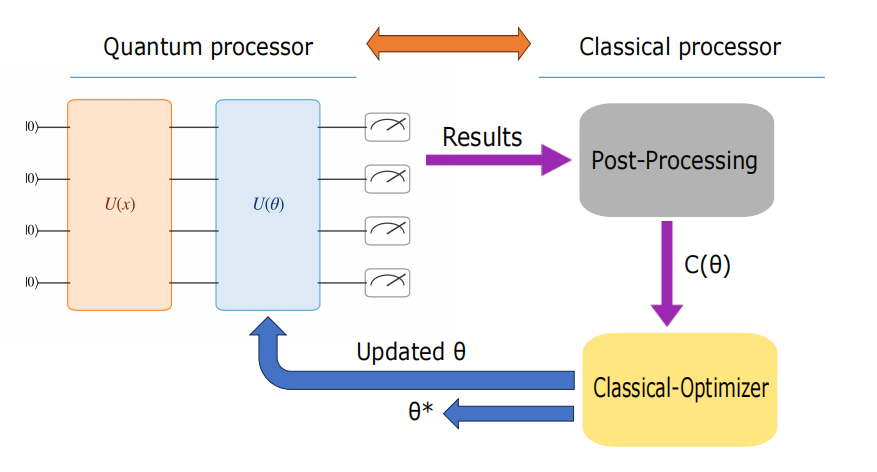}
    \caption{Schematic of a variational quantum algorithms (VQA). Here, $U(x)$ denotes the data encoding layer, which maps the classical input $x$ to the quantum state space; $U(\boldsymbol{\theta})$ represents the variational parameter layer with trainable parameters $\boldsymbol{\theta}$.}
    \label{fig:2}
\end{figure}

Variational Quantum Algorithms (VQA) \cite{r15,r16} represent a class of classical-quantum hybrid computing frameworks tailored for near-term quantum devices. Their core idea is to prepare tunable quantum states using parameterized quantum circuits, and iteratively update the circuit parameters via classical optimizers to optimize a given cost function, with the specific workflow illustrated in Fig.~\ref{fig:2}.

Formally, a variational quantum algorithm consists of a parameterized quantum circuit $U_{\theta}(x)$, where $x$ denotes classical input data and $\theta \in \mathbb{R}^{p}$ is a vector of trainable parameters. The circuit can be decomposed as $U_{\theta}(x)=U(\theta)U(x)$ and acts on an initial quantum state, which is typically chosen as the zero state $\rho_{0}=|0\rangle\langle0|$. The quantum circuit simultaneously performs the functions of data embedding and parameter modulation, and its output quantum state is expressed as
\begin{equation}
\rho(x,\theta)=U_{\theta}(x)\rho_{0}U_{\theta}^{\dagger}(x),
\end{equation}
where $\rho(x,\theta)$ is a density operator defined on the Hilbert space $\mathcal{H}$. The above process can be regarded as a quantum feature map, which embeds classical data into the quantum Hilbert space and adjusts the distribution structure of quantum states through trainable parameters.

Based on the prepared quantum states, a loss function is constructed by measuring certain Hermitian observables $O$:
\begin{equation}
C(\boldsymbol{\theta}) = \mathrm{Tr}\!\left[ \rho(x,\boldsymbol{\theta}) \, O \right],
\end{equation}
where $O$ is a Hermitian operator acting on the Hilbert space $\mathcal{H}$.
The goal of variational optimization is to find the optimal parameters that minimize the cost function (achieve the extremum of the cost function):
\begin{equation}
\boldsymbol{\theta}^* = \arg \min_{\boldsymbol{\theta}} C(\boldsymbol{\theta}),
\end{equation}
where the parameter update process is accomplished by classical optimization algorithms, with the measurement results of the quantum circuit serving as feedback to form a classical-quantum closed-loop iterative optimization process.

In this paper, variational quantum algorithms are primarily used as a tool for model construction and parameter optimization. The quantum circuit is responsible for quantum state preparation and measurement based on input data and parameters, while the update of model parameters is completed by classical optimizers, thus forming a classical-quantum hybrid computing paradigm. Detailed specifics are elaborated in the next chapter.

\section{Classical-Quantum Hybrid Support Vector Regression Algorithm}
\label{sec:Algorithm}
In this chapter, a classical-quantum hybrid support vector regression algorithm is proposed. First, a training method for quantum feature mapping is presented, and then the constructed quantum matrix is embedded as a subroutine into the solution procedure of the classical-quantum hybrid support vector regression model. Based on the given dataset $D = \{(x_i, y_i) \mid x_i \in \mathbb{R}^n, y_i \in \mathbb{R}, i=1,\ldots,N\}$, the regression algorithm proposed in this work consists of six steps, as detailed below.

\setlength{\parindent}{1em} 

\textbf{Step 1:} Perform necessary preprocessing on the original data, including normalization or standardization, and divide the dataset into a training set $T = \{ (x_i, y_i) \},\; i = 1, \dots, M$ and a test set $S = \{ x_k \},\; k = 1, \dots, Z$.
\begin{figure}[htbp]
    \centering
    \includegraphics[width=0.65\textwidth]{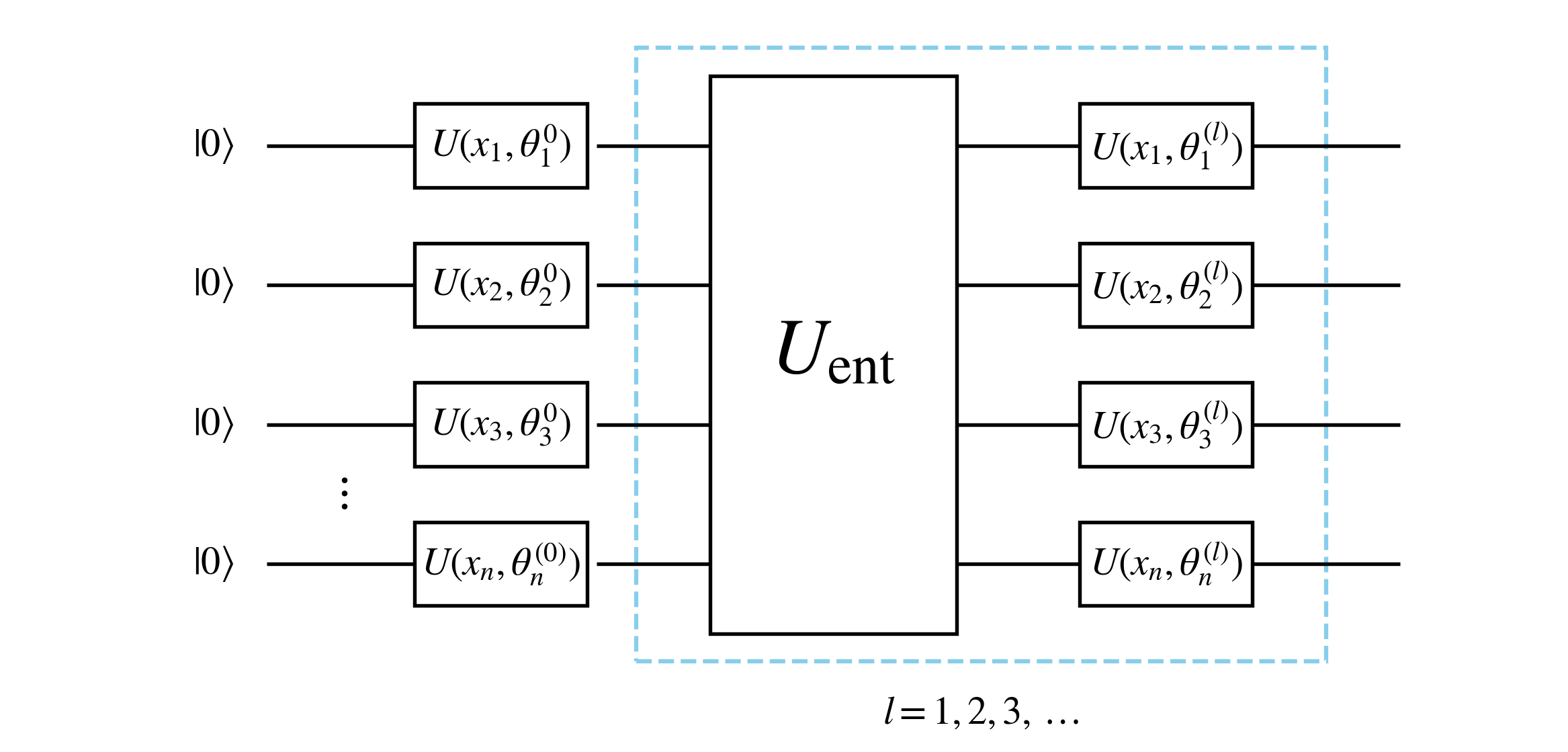}
    \caption{Circuit framework of $U(x,\boldsymbol{\theta})$. $U_i(x,\boldsymbol{\theta}_i)$ denotes a single-qubit rotational gate, and $U_{\text{ent}}$ is the entanglement layer.}
    \label{fig:3}
\end{figure}

\textbf{Step 2:} Select an appropriate quantum feature mapping circuit with trainable parameters $\theta$, and design a loss function suitable for regression tasks to train the parameters $\theta$ in the quantum feature mapping, obtain the trained parameters $\theta^*$, and then map the classical data $x$ to the quantum state $|\psi(x,\theta^*)\rangle$.

\textbf{Step 3:} Calculate the fidelity between quantum state samples, construct the quantum kernel matrix, and embed it as a subroutine into the solution process of the classical-quantum hybrid support vector regressor.

\textbf{Step 4:} Use a quantum circuit to compute $L(\alpha)$ (Eq.~\eqref{eq:svr_loss}), and solve for the normalized solution vector $|\alpha^*\rangle$ combined with classical optimization methods.

\textbf{Step 5:} With the goal of minimizing the mean squared error, approximately estimate the scale of the normalized solution vector and the bias term $b$, and finally obtain the regression coefficients $\boldsymbol{\alpha}^*$ and $b$.

\textbf{Step 6:} Calculate the quantum kernel function $K(x_i, x)$ between the test sample $x \in S$ and all training samples $x_i, i = 1, \dots, M$. Using these quantum kernel values, the prediction function for the test sample can be obtained as:
\begin{equation}
f(x) = \sum_{i=1}^{M} \alpha_i^* K(x_i, x) + b.
\label{eq:f}
\end{equation}

Section~\ref{sec:Maps} describes the specific procedures of Algorithm Steps 2 and 3 in detail, including the training process of quantum feature mapping and the construction method of the quantum kernel matrix. Section~\ref{sec:Regression} elaborates on Steps 4 and 5, introducing the quantum computing method for the optimization problem of the regression model, as well as the subsequent process of estimating the scale of the normalized solution vector and the model bias term using classical methods.

This paper adopts the architecture of the trainable quantum feature mapping proposed in Ref. \cite{r29}, which has achieved excellent performance in classification tasks. To adapt it to regression tasks, a new loss function is designed in this paper to train the trainable quantum feature mapping, such that the distribution of the mapped samples in the Hilbert space can more accurately reflect the relative relationships between sample labels, thereby facilitating the regression model to learn the regression hyperplane.

\subsection{Training of Quantum Feature Maps}
\label{sec:Maps}
The quantum kernel function is a key factor influencing the performance of regression models based on kernel methods. A quantum kernel function is induced by a quantum feature mapping circuit, and its specific form depends on the architecture of the quantum circuit. Different parameterized layers, entanglement structures, and data encoding strategies lead to variations in the distribution of quantum states in the feature space, thereby affecting the learning behavior of the regression model. This paper adopts the architecture of quantum feature mapping proposed in Ref. \cite{r29} (Fig.~\ref{fig:3}) with the following structure:
\begin{equation}
\begin{split}
|\psi(x,\boldsymbol{\theta})\rangle 
&= U(x,\boldsymbol{\theta})|0^{\otimes n}\rangle \\ 
&= U_l(x,\boldsymbol{\theta}_l)\, U_{\text{ent}} \cdots 
\, U_2(x,\boldsymbol{\theta}_2)\, U_{\text{ent}} 
\, U_1(x,\boldsymbol{\theta}_1)|0^{\otimes n}\rangle,
\end{split}
\end{equation}
where $U_i(x,\boldsymbol{\theta}_i)$ denotes a parameterized rotational gate for $i=1,2,\cdots,l$, $U_{\text{ent}} = \prod_{j=0}^{n-2} \text{CNOT}_{j,j+1}$ is used to introduce entanglement into the circuit, and $\theta$ is the parameter vector.  The parameters of the rotational gates in this structure can be optimized through training, enabling the quantum feature mapping to adapt to different data distributions or task requirements. The depth of the quantum circuit is specified by the researcher, and stacking multiple layers can further enhance tunability and representational capability.

The quantum kernel function generated by the above quantum feature mapping structure takes the following form:
\begin{equation}
K(x_i, x_j)
=
\left|
\langle 0|^{\otimes n}
U^{\dagger}(x_j,\theta)
U(x_i,\theta)
|0\rangle^{\otimes n}
\right|^{2}.
\label{eq:qk}
\end{equation}
To compute Eq.~\eqref{eq:qk}, this paper adopts the $\text{Bell-Basis}$ algorithm proposed by the authors of Ref. \cite{r31}, whose quantum circuit structure is shown in Fig.~\ref{fig:1}.

To determine the parameters $\theta$ of the quantum feature mapping circuit, a loss function needs to be defined to guide parameter optimization. Samples are encoded into quantum states via quantum circuits, and the design of the loss function affects the distribution of these quantum states in the Hilbert space, determining the representational structure learned by the model in the mapped feature space. For regression tasks, an ideal quantum mapping should ensure that the relative geometric structure of the mapped samples is consistent with the label space i.e., quantum states corresponding to samples with similar labels are closer in the Hilbert space, while samples with large label differences have greater discriminability in the Hilbert space.

The quantum regression loss (QRL) function designed in this paper is as follows:
\begin{equation}
L(\boldsymbol{\theta}) =
\sum_{i=1}^{M} \sum_{j=i}^{M}
w_{i,j}
\left(
d_{\boldsymbol{\theta}}(\boldsymbol{x}_i, \boldsymbol{x}_j)
-
\frac{\left| y_i - y_j \right|}
{\left| y_{\text{max}} - y_{\text{min}} \right|}
\right)^2,
\label{eq:qfm_loss}
\end{equation}
where $d_{\boldsymbol{\theta}}(\boldsymbol{x}_i, \boldsymbol{x}_j) = 1 - \left| \langle \psi(x_i, \boldsymbol{\theta}) | \psi(x_j, \boldsymbol{\theta}) \rangle \right|^2$ is used to evaluate the distance between two quantum states. $w_{i,j}$ is a Gaussian weighting coefficient determined by the labels $y$, defined as:
\begin{equation}
w_{i,j}
=
\frac{e^{-\frac{(y_i - y_j)^2}{2\sigma^2}} + g}
{\sum\limits_{i=1}^{M} \sum\limits_{j=i}^{M}
\left( e^{-\frac{(y_i - y_j)^2}{2\sigma^2}} + g \right)} ,
\end{equation}
where $\sigma$ controls the neighborhood size (i.e., the standard deviation of the Gaussian kernel), and $g$ is a constant with a small scale. The absence of this term may lead to the neglect of the influence of sample pairs with large label differences, thereby causing them to be embedded too closely in the feature space.

The loss function proposed in this paper is inherently consistent with traditional kernel alignment methods \cite{r21,r22,r23,r24} in terms of design philosophy. The core objective of traditional kernel alignment methods is to align the learned kernel matrix with the target kernel induced by labels, which constrains the learning process of feature mapping by maximizing the alignment between the kernel matrix and the label matrix, thereby guiding the feature mapping to characterize the sample similarity structure related to labels. The loss function constructed in this paper directly takes the similarity relationship in the label space as a supervision signal to train the quantum feature mapping. This training mechanism enables the quantum kernel to explicitly encode the continuous structure implied by labels, avoiding the degeneracy of the kernel matrix into an identity matrix, and maintaining the consistency between the sample similarity relationship in the feature space and the label structure, thus improving the modeling capability and generalization performance of the regression model for the target function.

Under the constraint of the quantum regression loss function, if the difference between two samples in the label space is small, their corresponding quantum states should be closer in the Hilbert space; conversely, when the label difference is large, their quantum states should be geometrically far apart. In metric learning, RM-Loss \cite{r35,r36} imposes constraints on feature representations to make the distance relationship of samples in the feature space as consistent as possible with the Euclidean distance between their labels, thereby achieving geometric structural alignment between the feature space and the label space. Although the method in this paper cannot strictly establish a topological isomorphism between the label space and the quantum state space, optimizing the parameters of the quantum circuit can maintain the relative distance structure between samples at the geometric level, enabling the constructed quantum kernel to effectively characterize the similarity information in the label space. Thus, the quantum feature mapping learns a quantum embedding that can represent continuous label differences, making data with disordered distribution in the original feature space easier to be organized into a structure close to a certain hyperplane in the high-dimensional quantum state space.

The quantum kernel parameters $\boldsymbol{\theta}$ are optimized using the gradient descent method through the following five steps:

\indent \textbf{1.} Initialize parameters: Randomly initialize the parameter vector $\theta^{(0)}$, set the learning rate $\mu$ and convergence threshold $\epsilon$.

\textbf{2.} Quantum kernel construction and loss calculation: For the training data $\{x_i, y_i\}$, generate quantum states $|\psi(x_i,\theta)\rangle$ via the parameterized quantum circuit (Fig.~\ref{fig:1}), construct the quantum kernel
\begin{equation}
    K_\theta(x_i,x_j)
    = \big|\langle \psi(x_i,\theta) \mid \psi(x_j,\theta) \rangle\big|^2,
\end{equation}
and compute the loss function $L(\theta)$.

\textbf{3.} The derivatives of the quantum kernel with respect to each parameter are calculated using the parameter-shift rule, and the chain rule is then applied to obtain the gradient of the loss function with respect to each parameter, $\nabla_{\theta}L(\theta)$.

\textbf{4.} Parameter update:
\begin{equation}
    \theta^{(t+1)} = \theta^{(t)} - \mu \, \nabla_\theta L(\theta^{(t)}).
\end{equation}

\textbf{5.} Convergence judgment: Stop the iteration when $|L(\theta^{(t+1)}) - L(\theta^{(t)})| < \epsilon$
or the maximum number of iterations is reached, and obtain the optimized parameters $\theta^*$.

\begin{algorithm}[H]
\caption{Optimization of Quantum Feature Map Parameters}
\label{alg:qfm}
\begin{algorithmic}[1]

\STATE \textbf{Input:} Training set $\mathcal{D}=\{(x_i,y_i)\}_{i=1}^{M}$, initial parameters $\theta^{(0)}$, learning rate $\mu$, maximum iterations $T$, threshold $\epsilon$
\STATE \textbf{Output:} Optimized parameters $\theta^\ast$

\FOR{$t = 0,1,\dots,T-1$}
    \STATE Prepare quantum feature states $|\psi(x_i,\theta^{(t)})\rangle = U(x_i,\theta^{(t)})|0^{\otimes n}\rangle$
    \STATE Compute the loss $L(\theta^{(t)})$ according to Eq.~\eqref{eq:qfm_loss}
    \STATE Compute the gradient $\nabla_{\theta} L(\theta^{(t)})$
    \STATE Update parameters
    \[
    \theta^{(t+1)} = \theta^{(t)} - \mu \nabla_{\theta} L(\theta^{(t)})
    \]
    \STATE Compute the loss $L(\theta^{(t+1)})$
    \IF{$|L(\theta^{(t+1)}) - L(\theta^{(t)})| < \epsilon$}
        \STATE \textbf{break}
    \ENDIF
\ENDFOR

\STATE \textbf{return} $\theta^\ast = \theta^{(t+1)}$

\end{algorithmic}
\end{algorithm}

\subsection{Regression Process}
\label{sec:Regression}
This section consists of two parts: First, Section~\ref{sec:Problem} and Section~\ref{sec:Methods} introduce the classical-quantum hybrid workflow of the Least Squares Support Vector Regression (LS-SVR) model, including two key steps: computing the optimization objective of the LS-SVR dual problem using quantum methods and solving it with a classical optimizer. Second, since the solution vector obtained from the classical-quantum hybrid workflow essentially corresponds to a normalized quantum state, which only characterizes the direction of the solution in the parameter space but lacks global scale information, Section~\ref{sec:Vector} of this paper approximates the scale factor and bias term of the solution vector by minimizing the mean squared error of the training samples.

This paper adopts the improved Least Squares Support Vector Regressor \cite{r50}, whose training phase requires solving a linear system with a form similar to that of the Least Squares Support Vector Classifier. From a theoretical perspective, quantum linear system solving algorithms (e.g., the HHL algorithm) have been proposed for accelerating the solution of linear systems under certain conditions. However, the coefficient matrix of the Least Squares Support Vector Regressor is mainly composed of a highly dense kernel matrix, which fails to meet the HHL algorithm's requirements for sparsity and an efficient matrix oracle, making it difficult to achieve effective acceleration in practical quantum machine learning scenarios. Based on this, this paper constructs a classical-quantum hybrid support vector regression (CQH-SVR) model from the perspective of variational methods and quantum kernel estimation techniques.

\subsubsection{Formulation of the Optimization Problem}
\label{sec:Problem}
First, the convex optimization problem in Eq.~\eqref{eq:svr_dual} is formulated as follows:
\begin{equation}
\min_{\alpha} \, L(\alpha) = \frac{1}{2} \langle\alpha|K|\alpha\rangle - a \langle\alpha|y\rangle +  \lambda l^2(\alpha),
\label{eq:svr_loss}
\end{equation}
where $K_{ij}$ denotes the element of the kernel matrix $K$, defined as $K_{ij} = k(x_i, x_j) + \frac{\delta_{ij}}{\gamma}$; $|y\rangle$ is the quantum state obtained by normalizing the label vector $\mathbf{y} = (y_1, \dots, y_M)$; $a = \|\mathbf{y}\|$; $\lambda$ is the penalty parameter; and $l(\alpha) = \sum_{i=1}^M \alpha_i$. The constraint $\sum_{i=1}^M \alpha_i = 0$ is incorporated as a penalty term in the optimization.

\subsubsection{Quantum Computing Methods}
\label{sec:Methods}
This subsection introduces the quantum computing implementation method for Eq.~\eqref{eq:svr_loss}, designing corresponding quantum circuits for each term in the equation and obtaining the numerical value of each term through repeated measurements. The specific process is divided into the following three parts:

\noindent\textbf{\normalsize Part 1.} Quantum Computing Process for $\langle \alpha |K| \alpha \rangle$

The calculation of the first term $\langle\alpha|K|\alpha\rangle$ in Eq.~\eqref{eq:svr_loss} can draw on the solution method for the Variational Quantum Eigensolver (VQE) problem \cite{r37,r38,r39,r40,r41,r42}. The VQE problem is based on the concept of classical-quantum hybrid solution for Variational Quantum Algorithms (VQA), solving the eigenproblem of the ground state energy of a quantum system i.e., the ground state energy of the system is the minimum value among all possible expectation values of the Hamiltonian. It uses a parameterized quantum circuit to prepare the wavefunction of the quantum system, then adjusts the circuit parameters via classical optimization algorithms to minimize the expectation value of the Hamiltonian, thereby approximating the ground state energy. The Hamiltonian for this process can be decomposed into a linear combination of unitary matrices, with the most convenient representation being Pauli operators. As the number of qubits in the system increases, the matrix dimension grows exponentially, making it impossible to efficiently solve the kernel matrix in polynomial time; adhering to Pauli decomposition leads to low efficiency, and the technique of randomized measurement can alleviate this issue. First, we express the $M \times M$ kernel matrix $K$ in the form of a tensor product:
\begin{equation}
\begin{aligned}
K &= \sum_{i} K_{x^{(i)}, y^{(i)}} \, | x^{(i)} \rangle \langle y^{(i)} |, \\
  &= \sum_{i} K_{x^{(i)}, y^{(i)}} \, 
      | x_1^{(i)} \rangle \langle y_1^{(i)} | 
      \otimes | x_2^{(i)} \rangle \langle y_2^{(i)} | 
      \otimes \cdots \otimes | x_m^{(i)} \rangle \langle y_m^{(i)} |.
\end{aligned}
\end{equation}
where $i$ is the entry index, and $K_{x^{(i)}, y^{(i)}}$ is the element at position $(x^{(i)}, y^{(i)})$. Each operator $|x_j^{(i)}\rangle \langle y_j^{(i)}|$ corresponds to one of the following four operators: 
$|0\rangle \langle 0| = (I + Z)/2$, 
$|0\rangle \langle 1| = (X - iY)/2$, 
$|1\rangle \langle 0| = (X + iY)/2$, or 
$|1\rangle \langle 1| = (I - Z)/2$.
Accordingly, the kernel matrix can be expressed as
\begin{equation}
K = \sum_i K_{x^{(i)},y^{(i)}} \sum_j \frac{1}{2^m} \sigma_{j^{(i)}},
\end{equation}
where each $\sigma_{j^{(i)}}$ represents one of the $2^m$ Pauli strings.
To perform randomized measurement of matrix $K$, we first sample $(i)$ according to $q(i) = \frac{|K_{x^{(i)}, y^{(i)}}|}{\sum_{i} |K_{x^{(i)}, y^{(i)}}|}$, then flip $m$ unbiased coins to obtain $j^{(i)}$ for each $\sigma_{j^{(i)}}$. According to Hoeffding's inequality, we require $O\left(\log(\delta^{-1}) C^2 / \varepsilon^2\right)$ samples to achieve a measurement precision of $\varepsilon$ with a failure probability of $\delta$, where $C = \sum_{j} |\lambda_j|$ \cite{r43}.

\begin{figure}[!t]
    \centering
    \includegraphics[width=0.6\textwidth]{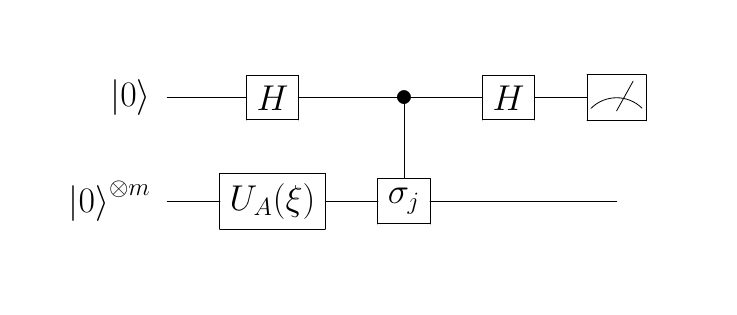}
    \caption{Hadamard-test circuit for estimating the expectation value $\langle\alpha|\sigma_j|\alpha\rangle$.The parameterized circuit $U_A(\xi)$ prepares the variational state $|\alpha\rangle$, and $\sigma_j$ denotes a Pauli-string unitary obtained from the Pauli decomposition of the kernel matrix.}
    \label{fig:4}
\end{figure}

The energy (expectation value) of the decomposed Pauli strings can be measured using the Hadamard test circuit shown in Fig.~\ref{fig:4}, and the expectation value of the Pauli string $\langle \alpha | \sigma_j | \alpha \rangle$ is obtained via the ancillary qubit as $2P(0)-1$, where $|\alpha\rangle = U_A(\xi) |0\rangle^{\otimes m}$.

\noindent\textbf{\normalsize Part 2.} Quantum Computing Process for $\langle \alpha | y \rangle$

\begin{figure}[!t]
    \centering     
    \includegraphics[width=0.32\textwidth, keepaspectratio]{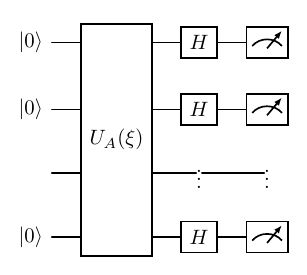}
    \caption{Quantum circuit for evaluating the penalty term $l^2(\alpha)$.
The parameterized circuit $U_A(\xi)$ prepares the variational state $|\alpha\rangle$, and $l^2(\alpha)$ is obtained from the probability of measuring the state $|0\rangle^{\otimes n}$.}
    \label{fig:5}
\end{figure}

To compute $\langle\alpha|y\rangle$ (the second term in Eq.~\eqref{eq:svr_loss}), this paper adopts the following steps:

\setlength{\parindent}{1em} 

\normalsize (1) Construct the initial superposition state:
    \begin{equation}
        |\Psi\rangle = \frac{1}{\sqrt{2}} \left( |0\rangle |\alpha\rangle + |1\rangle |y\rangle \right),
    \end{equation}
    where $|\Psi\rangle$ can be constructed via a Hadamard circuit after obtaining the $U$ circuits corresponding to the prepared quantum states $|\alpha\rangle$ and $|y\rangle$.

\normalsize (2) Apply a Hadamard gate to the ancillary qubit and measure the probability that the first qubit is in the $|0\rangle$ state to obtain the real part of the inner product:
    \begin{equation}
        \text{Re}\langle \alpha|y\rangle = 2 p_0 - 1,
    \end{equation}
    where $p_0$ is the probability of measuring the first qubit in the $|0\rangle$ state.

\normalsize (3) Apply the phase gate $S^+ = \mathrm{diag}(1,-i)$ to the ancillary qubit of the initial superposition state $|\Psi\rangle$, then execute step (2) to obtain the imaginary part $\mathrm{Im}\langle \alpha | y \rangle$.

\normalsize (4) Reconstruct the complete inner product from the measured real and imaginary parts:
    \begin{equation}
        \langle \alpha|y\rangle = \text{Re}\langle \alpha|y\rangle + i\, \text{Im}\langle \alpha|y\rangle.
    \end{equation}

\noindent\textbf{\normalsize Part 3.} Quantum Computing Process for $l^2(\alpha)$

$l^2(\alpha)$ (the third term in Eq.~\eqref{eq:svr_loss}) can be solved using the circuit shown in Fig.~\ref{fig:5}, with the result revealed by multiplying the probability of measuring all qubits in the $|0\rangle^{\otimes n}$ state by $2^n$. For a quantum state $|\alpha\rangle = \displaystyle\sum_{x \in \{0,1\}^n} \alpha_x |x\rangle$ (where $\displaystyle\sum_x |\alpha_x|^2 = 1$), after applying $H^{\otimes n}$, the probability of measuring all qubits in the $|0\rangle^{\otimes n}$ state is:
\begin{equation}
P(|0\rangle^{\otimes n}) = \frac{1}{2^n} \left| \sum_x \alpha_x \right|^2.
\end{equation}

\begin{algorithm}[!t]
\caption{CQH-SVR}
\label{alg:cqh_svr}
\begin{algorithmic}[1]

\STATE \textbf{Input:} Training set $\mathcal{D}=\{(x_i,y_i)\}_{i=1}^{M}$, optimized parameters $\theta^\ast$ from Algorithm~\ref{alg:qfm}, maximum iterations $T$, threshold $\epsilon$
\STATE \textbf{Output:} Regression coefficients $\boldsymbol{\alpha}^\ast$, bias $b$

\STATE Initialize quantum kernel matrix $K \in \mathbb{R}^{M\times M}$

\FOR{$i=1$ to $M-1$}
    \FOR{$j=i+1$ to $M$}
        \STATE Prepare quantum states $|\psi(x_i,\theta^\ast)\rangle = U(x_i,\theta^\ast)|0^{\otimes n}\rangle$ 
and $|\psi(x_j,\theta^\ast)\rangle = U(x_j,\theta^\ast)|0^{\otimes n}\rangle$
        \STATE Compute kernel element $K_0(x_i,x_j)=|\langle\psi(x_i,\theta^\ast)|\psi(x_j,\theta^\ast)\rangle|^2$
    \ENDFOR
\ENDFOR

\STATE Construct kernel matrix
\[
K = K_0 + K_0^T + \frac{1}{\gamma}I_M
\]

\FOR{$t=0,1,\dots,T-1$}
    \STATE Prepare quantum state $|\alpha(\xi^{(t)})\rangle = U(\xi^{(t)})|0^{\otimes n}\rangle$
    \STATE Compute the loss $L(\xi^{(t)})$ according to Eq.~\eqref{eq:svr_loss}
    \STATE Update parameters $\xi^{(t+1)}$ using classical optimizer (e.g., COBYLA)
    \IF{$|L(\xi^{(t+1)})-L(\xi^{(t)})|<\epsilon$}
        \STATE \textbf{break}
    \ENDIF
\ENDFOR

\STATE Obtain optimal state $|\alpha^\ast\rangle = U(\xi^\ast)|0^{\otimes n}\rangle$

\STATE Initialize scaling factor $s$ and bias $b$

\STATE Compute regression coefficients $\boldsymbol{\alpha}^\ast = s\cdot |\alpha^\ast\rangle$

\STATE Compute prediction function
\[
f(x_j)=\sum_{i=1}^{M}\alpha_i^\ast K(x_i,x_j)+b
\]

\STATE Optimize $s$ and $b$ by minimizing $L(s,b)$ according to Eq.~\eqref{eq:ls_loss}

\STATE \textbf{return} $\boldsymbol{\alpha}^\ast,\, b$

\end{algorithmic}
\end{algorithm}

At this point, the quantum computing methods for Eq.~\eqref{eq:svr_loss} have all been described. The Lagrange multiplier vector can then be solved by combining with a classical optimizer. After the above workflow, the optimal Lagrange multiplier vector $|\alpha^*\rangle$ output by the quantum circuit is a normalized quantum state, which only determines the direction of the solution but not the global scale. Since the prediction function of SVR is highly sensitive to the magnitude of $\alpha^*$, neglecting scale correction will lead to prediction bias. Therefore, this paper treats the scale and bias term as parameters to be solved, and approximates them by minimizing the mean squared error of the training set.

\subsubsection{Scale and Bias Estimation of the Solution Vector}
\label{sec:Vector}
Regression prediction can only be performed after obtaining the optimal dual solution during the training phase, as the construction of the regression function relies on this optimal solution $\alpha^*$. The above quantum-classical subroutine yields the normalized solution vector $|\alpha^*\rangle=\frac{1}{s}\alpha^*$, where $s=\|\alpha^*\|$ is the scale factor. To solve for the scale factor $s$ and bias term $b$, this paper designs an approximate estimation method as follows:

\begin{equation}
\begin{gathered}
\min_{s,b} \quad L(s,b) = \frac{1}{M} \sum_{i=1}^{M} \left\| y_i - \left( s \cdot K_i^{\top} |\alpha^*\rangle + b \right) \right\|_2^2 ,\\
\text{s.t.} \quad f(x_i) = s \cdot K_i^{\top} |\alpha^*\rangle + b , \quad i=1,2,\dots,M .
\end{gathered}
\label{eq:ls_loss}
\end{equation}
where $K_i$ is a vector composed of elements in the $i$-th row of the quantum kernel matrix $K$. After solving for the scale factor $s$ and bias term $b$, we obtain the prediction equation (Eq.~\eqref{eq:f}) required for the testing phase.

\section{Numerical experiments}
\label{sec:experiments}
Given the limitations of current Noisy Intermediate-Scale Quantum (NISQ) devices in terms of qubit scale and noise level, quantum kernel-based models cannot yet exhibit theoretical quantum speedup on real quantum hardware at this stage \cite{r44,r45}. Therefore, consistent with the experimental paradigms of existing quantum machine learning research \cite{r13,r46,r47}, the core objective of the experiments in this paper is not to verify the training speed, but to validate the feasibility of the proposed algorithm and its prediction accuracy in regression tasks under a noiseless simulation environment. For this purpose, the proposed algorithm is implemented in Qiskit's Statevector simulator, and regression experiments are conducted using the Financial dataset \cite{r25}, NASA dataset \cite{r26}, and California Housing dataset \cite{Pace} to verify the effectiveness of the proposed method.

In the experiments, to eliminate differences in feature dimensions and numerical ranges, the data is preprocessed. Standardization is adopted in the numerical experiments of Section~\ref{sec:Numerical}, adjusting the data to have zero mean and unit variance. In contrast, normalization is used in the numerical experiments of Section~\ref{sec:for}, scaling the data to the range $[0, 1]$. Different processing methods are designed to meet the specific requirements of each experiment for data distribution and model training stability. In the classical parameter optimization process, the COBYLA optimizer is employed in the experiments, primarily because this optimizer does not rely on gradient information, can efficiently perform searches in high-dimensional parameter spaces, and features simple implementation and strong adaptability, making it suitable for the optimization process of variational quantum circuits. Additionally, quantum gradient-based optimization strategies can serve as alternative options \cite{r48,r49}; these strategies directly compute the derivatives of expectation values based on the outputs of variational quantum circuits, thereby supporting gradient-based parameter updates.

\subsection{Numerical Experiments for Quantum Regression Loss}
\label{sec:Numerical}

\begin{figure}[!t]
    \centering
    \includegraphics[width=0.6\textwidth, keepaspectratio]{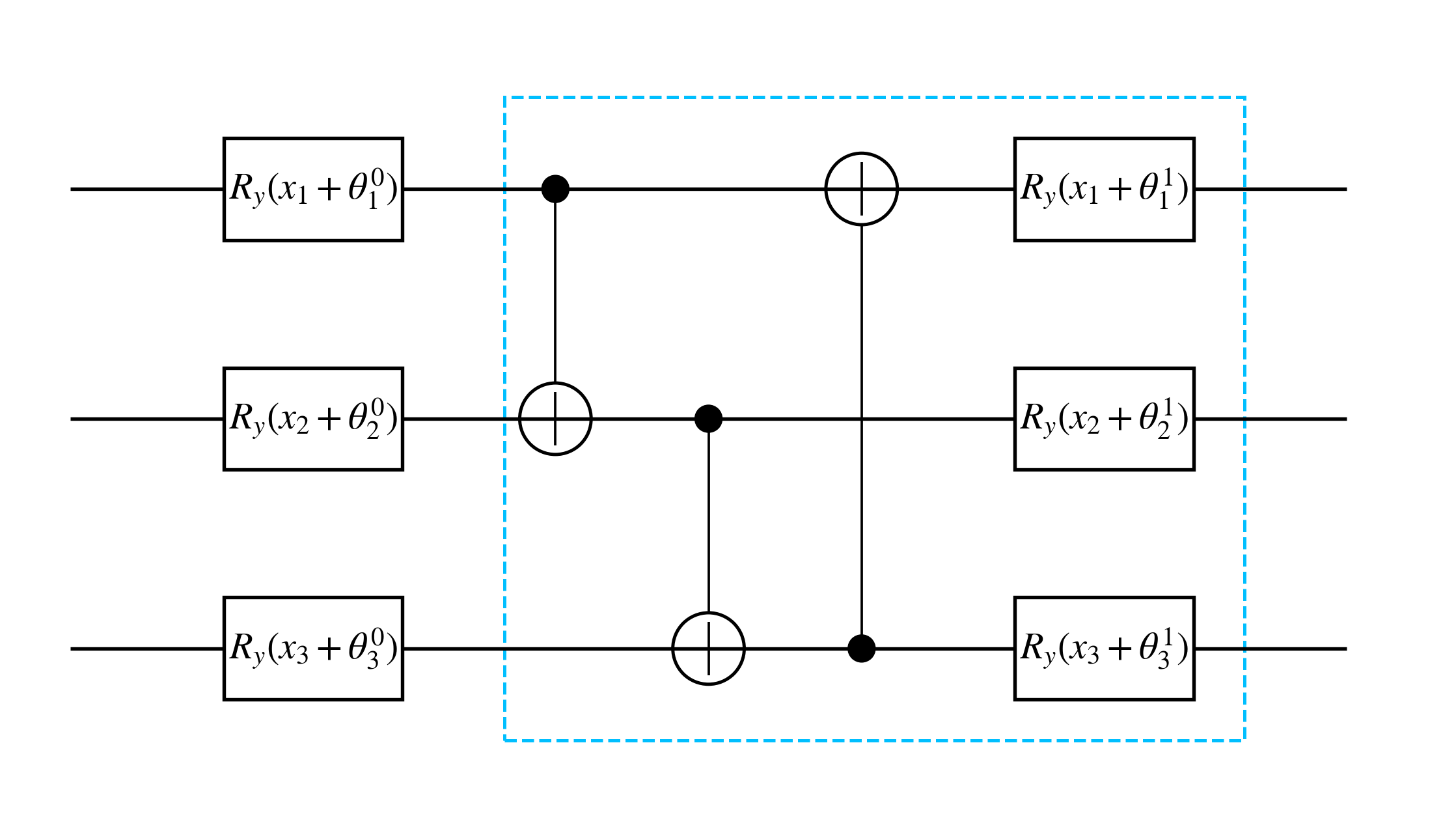}
    \caption{Framework of the quantum feature mapping used in the simulation.}
    \label{fig:6}
\end{figure}

To verify the effectiveness and feasibility of the proposed quantum regression loss function, regression experiments are conducted on three real-world datasets. For each dataset, the parameters of the quantum feature mapping are first optimized using the proposed quantum regression loss function, and the resulting quantum kernel matrix is then incorporated into the classical SVR model for regression prediction. The architecture of the simulated quantum feature mapping is shown in Fig.~\ref{fig:6}, where the dashed box contains entangling gates and rotation gates. In the experiments, a two-layer repeated structure composed of basic quantum gates is adopted.

To evaluate the performance of the proposed method, comparative experiments are conducted using SVR models with the classical RBF, Linear, and Poly kernels, together with the quantum kernel constructed from the ZZ feature map, as baseline methods. The evaluation metrics are RMSE and MAE:
\begin{equation}
\text{RMSE} = \sqrt{\frac{1}{M} \sum_{i=1}^{M} \left( y_i - f(x_i) \right)^2},
\end{equation}

\begin{equation}
\text{MAE} = \frac{\sum\limits_{i=1}^{M} \left| y_i - f(x_i) \right|}{M}.
\end{equation}
To ensure a fair comparison, both the baseline methods and the proposed method are evaluated under the same train--test split. The hyperparameters of the classical kernel-based SVR models are optimized via cross-validation. The quantum kernels are generated from the ZZ feature map and the trainable quantum feature map. Specifically, the trainable quantum feature map produces two types of quantum kernels, namely the Untrained quantum kernel and the Trained quantum kernel, corresponding to the kernel before and after optimization using the proposed quantum regression loss function, respectively. All quantum kernel matrices are treated as fixed kernels and directly incorporated into the classical dual solver of SVR. For each method, RMSE and MAE are computed on the test set and averaged over five independent runs to systematically evaluate the prediction performance and generalization ability of different kernel functions in real-world regression tasks.

\begin{figure}[!t]
    \centering
    \includegraphics[width=0.75\textwidth]{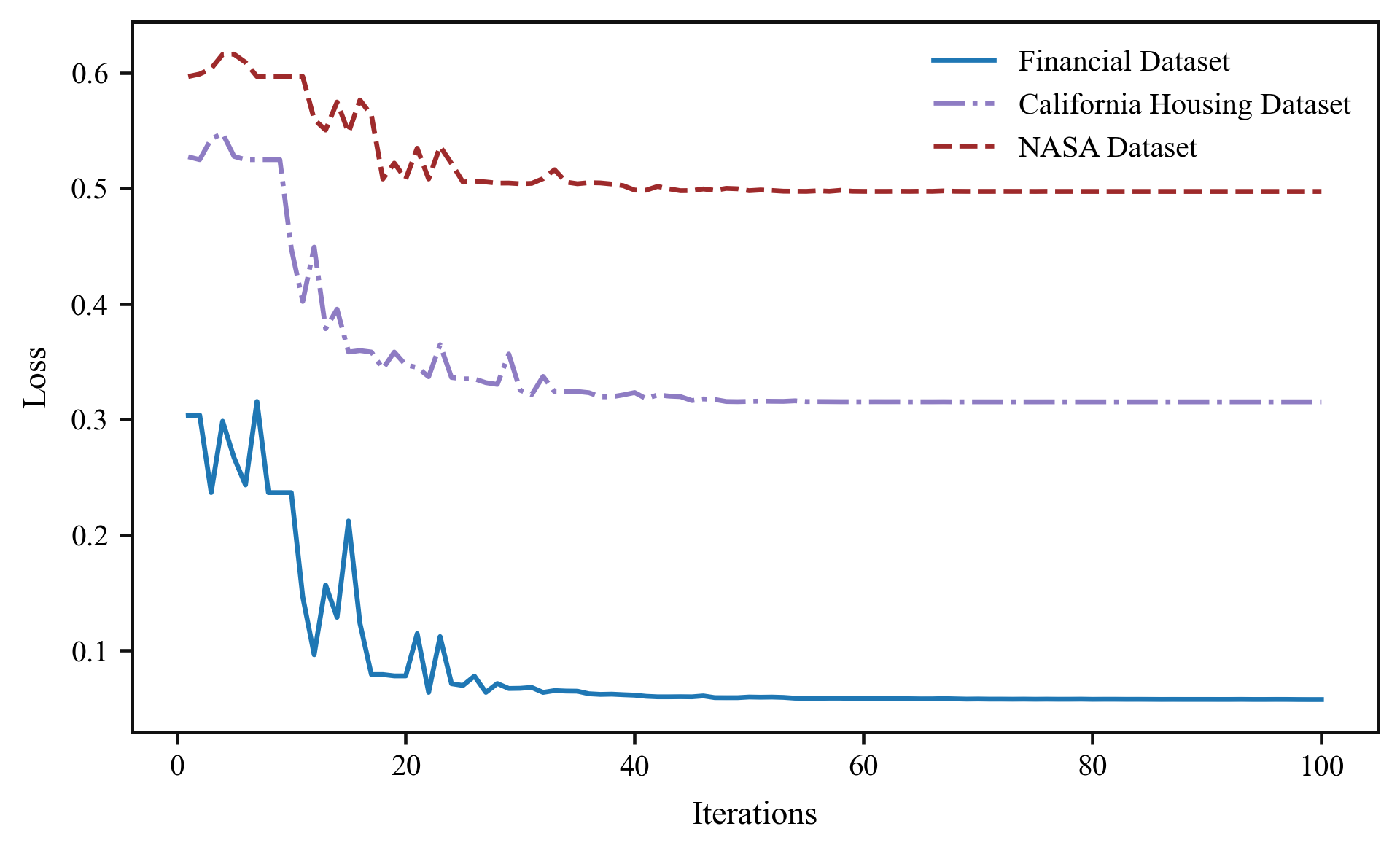}
    \caption{Training loss curves of the quantum feature mapping under different training scales. The small-scale experiment is conducted on the Financial dataset with 40 training samples, while the medium-scale experiments are conducted on the NASA dataset with 500 training samples and the California Housing dataset with 350 training samples. The quantum feature mapping parameters are optimized by minimizing the quantum regression loss function defined in Eq.~\eqref{eq:qfm_loss}, with the initial parameters set to $\theta=0$.}
    \label{fig:ab}
\end{figure}

The experiments are conducted under two settings, namely small-scale and medium-scale, in which quantum feature mapping circuits are trained using datasets of different sizes. In the small-scale experiment, 40 samples from the Financial dataset are used for training and 40 for testing. In the medium-scale experiments, 350 samples from the California Housing dataset are used for training and 150 for testing, while 500 samples from the NASA dataset are used for training and 200 for testing. The number of qubits used in the quantum circuits is determined according to the feature dimension of the input data, ensuring that each input feature is encoded by a corresponding qubit.

The optimization process of the quantum feature mapping circuit is illustrated in Fig.~\ref{fig:ab}. For the Financial dataset, a 3-qubit quantum circuit is employed for training, and the training loss eventually converges to approximately 0.05. For the California Housing dataset, the input features are first reduced to four dimensions using PCA, and a 4-qubit quantum circuit is employed for training, with the training loss converging to approximately 0.3. For the NASA dataset, a 5-qubit quantum circuit is employed for training, and the training loss eventually converges to approximately 0.5. The differences in the final loss values across these experiments are mainly attributed to factors such as the number of qubits, feature dimensions, and training sample sizes. Despite these differences, all experiments exhibit good convergence, indicating that the proposed quantum regression loss function can effectively optimize quantum feature mappings across different datasets and training sample sizes.

\begin{table}[!t]
\centering
\caption{Simulation results on the financial dataset with 40 training and 40 test samples: average RMSE and MAE achieved by quantum and classical kernels in the SVR model.}
\label{tab:kernel_performance1}

\renewcommand{\arraystretch}{1.2}
\setlength{\tabcolsep}{6pt}

\begin{tabular*}{\textwidth}{@{\extracolsep{\fill}}l l c c}
\toprule
\textbf{Model} & \textbf{Kernel} & \textbf{RMSE} & \textbf{MAE} \\
\midrule

\multirow{3}{*}{Classical kernel} 
& RBF    & 0.403 & 0.283 \\
& Poly   & 0.601 & 0.454 \\
& Linear & 0.704 & 0.491 \\

\addlinespace

\multirow{3}{*}{Quantum kernel} 
& ZZ feature map           & 1.781 & 1.300 \\
& Untrained quantum kernel & 0.390 & 0.271 \\
& Trained quantum kernel   & 0.350 & 0.260 \\

\bottomrule
\end{tabular*}
\end{table}

The detailed experimental results on the Financial dataset in the small-scale setting are presented in Table~\ref{tab:kernel_performance1}. The results show that the quantum kernel trained using the proposed quantum regression loss function achieves better prediction performance on the Financial dataset than the untrained quantum kernel. Compared with the untrained quantum kernel, the trained quantum kernel reduces the average RMSE and MAE by 10.3\% and 4.1\%, respectively, indicating that optimizing the quantum kernel with the quantum regression loss function can effectively improve its regression prediction performance on real-world data. Further comparisons with classical kernel functions show that the trained quantum kernel model achieves better overall prediction performance than SVR models with classical kernels, while the untrained quantum kernel exhibits prediction performance comparable to that of the classical RBF kernel. These results indicate that the adopted quantum feature mapping is well suited to the Financial dataset. In addition, the quantum kernel constructed using the ZZ feature map exhibits relatively weak prediction performance, suggesting limited compatibility between this feature mapping structure and the data characteristics. Therefore, the ZZ feature map is not considered in subsequent experiments.

The detailed experimental results on the California Housing and NASA datasets under the medium-scale setting are presented in Tables Table~\ref{tab:california_medium} and Table~\ref{tab:nasa_medium}, respectively. The results show that the trained quantum kernel achieves the best prediction performance on both datasets. Compared with the untrained quantum kernel, the trained quantum kernel reduces the average RMSE and MAE by 9.8\% and 10.4\%, respectively, on the California Housing dataset, and by 13.9\% and 14.0\%, respectively, on the NASA dataset. Meanwhile, the trained quantum kernel outperforms the classical SVR models with Linear, Poly, and RBF kernels on both datasets, indicating that the quantum regression loss function remains effective in optimizing quantum kernels with medium-scale training data. By combining the experimental results on the small-scale Financial dataset with those on the medium-scale California Housing and NASA datasets, it can be observed that the trained quantum kernel consistently achieves better prediction performance than both the untrained quantum kernel and classical kernel-based SVR models across different datasets. These results demonstrate that the proposed quantum regression loss function can effectively optimize quantum feature mappings across different datasets and training sample sizes, thereby improving the regression prediction performance of quantum kernel-based QSVR models.

\begin{table}[!t]
\centering
\caption{Simulation results on the California Housing dataset with 350 training and 150 test samples: average RMSE and MAE achieved by quantum and classical kernels in the SVR model.}
\label{tab:california_medium}

\renewcommand{\arraystretch}{1.2}
\setlength{\tabcolsep}{6pt}

\begin{tabular*}{\textwidth}{@{\extracolsep{\fill}}l l c c}
\toprule
\textbf{Model} & \textbf{Kernel} & \textbf{RMSE} & \textbf{MAE} \\
\midrule

\multirow{3}{*}{Classical kernel} 
& RBF    & 0.736 & 0.505 \\
& Poly   & 0.784 & 0.566 \\
& Linear & 0.767 & 0.565 \\

\addlinespace

\multirow{2}{*}{Quantum kernel} 
& Untrained quantum kernel & 0.764 & 0.559 \\
& Trained quantum kernel   & 0.689 & 0.501 \\

\bottomrule
\end{tabular*}

\end{table}

\begin{table}[!t]
\centering

\caption{Simulation results on the NASA dataset with 500 training and 200 test samples: average RMSE and MAE achieved by quantum and classical kernels in the SVR model.}
\label{tab:nasa_medium}

\renewcommand{\arraystretch}{1.2}
\setlength{\tabcolsep}{6pt}

\begin{tabular*}{\textwidth}{@{\extracolsep{\fill}}l l c c}
\toprule
\textbf{Model} & \textbf{Kernel} & \textbf{RMSE} & \textbf{MAE} \\
\midrule

\multirow{3}{*}{Classical kernel} 
& RBF    & 0.553 & 0.406 \\
& Poly   & 0.570 & 0.399 \\
& Linear & 0.731 & 0.542 \\

\addlinespace

\multirow{2}{*}{Quantum kernel} 
& Untrained quantum kernel & 0.574 & 0.457 \\
& Trained quantum kernel   & 0.494 & 0.393 \\

\bottomrule
\end{tabular*}

\end{table}

In the experimental setup of the quantum kernel, since we focus on the representation capability and training mechanism of the quantum kernel itself, fine-grained hyperparameter search and multiple rounds of tuning are not performed as in the classical kernel methods. Therefore, the current results mainly reflect the intrinsic performance of the quantum kernel under default or basic parameters. It can be expected that by further combining systematic parameter optimization strategies (e.g., finer kernel parameter search, adjustment of feature mapping depth and structure), the prediction performance of the quantum kernel model on both datasets can be further improved.

\subsection{Numerical Experiments for CQH-SVR}
\label{sec:for}
To verify the effectiveness and feasibility of the proposed CQH-SVR model, the financial dataset and the NASA dataset are selected in this section, and the same evaluation metrics as those used in Section~\ref{sec:Numerical} are adopted. This model employs a classical-quantum hybrid framework, where the quantum processor is responsible for mapping classical data and computing the loss value $L(\alpha)$, and the classical computer is used to optimize the rotation gate parameters in the $U(\xi)$ circuit to minimize the loss function $L(\alpha)$. After the optimization converges, the Lagrange multiplier vector $\alpha$ corresponding to the minimum loss value is retained, and the scale $s$ and bias term $b$ of the Lagrange multiplier vector are solved using the classical processing method proposed in this paper. Since all Lagrange multipliers are real numbers, to ensure that the quantum state remains within the real-amplitude subspace, the $R_y(\theta)$ rotation gate is selected as the trainable single-qubit gate in this study:
\begin{equation}
R_y(\theta) = \begin{pmatrix}
\cos\frac{\theta}{2} & -\sin\frac{\theta}{2} \\
\sin\frac{\theta}{2} & \cos\frac{\theta}{2}
\end{pmatrix}.
\end{equation}
This gate induces rotation along the $y$-axis of the Bloch sphere without introducing imaginary components, ensuring that the corresponding quantum state maintains a real-amplitude structure at all times.

\begin{figure}[!t]
    \centering
    \includegraphics[width=0.6\textwidth, keepaspectratio]{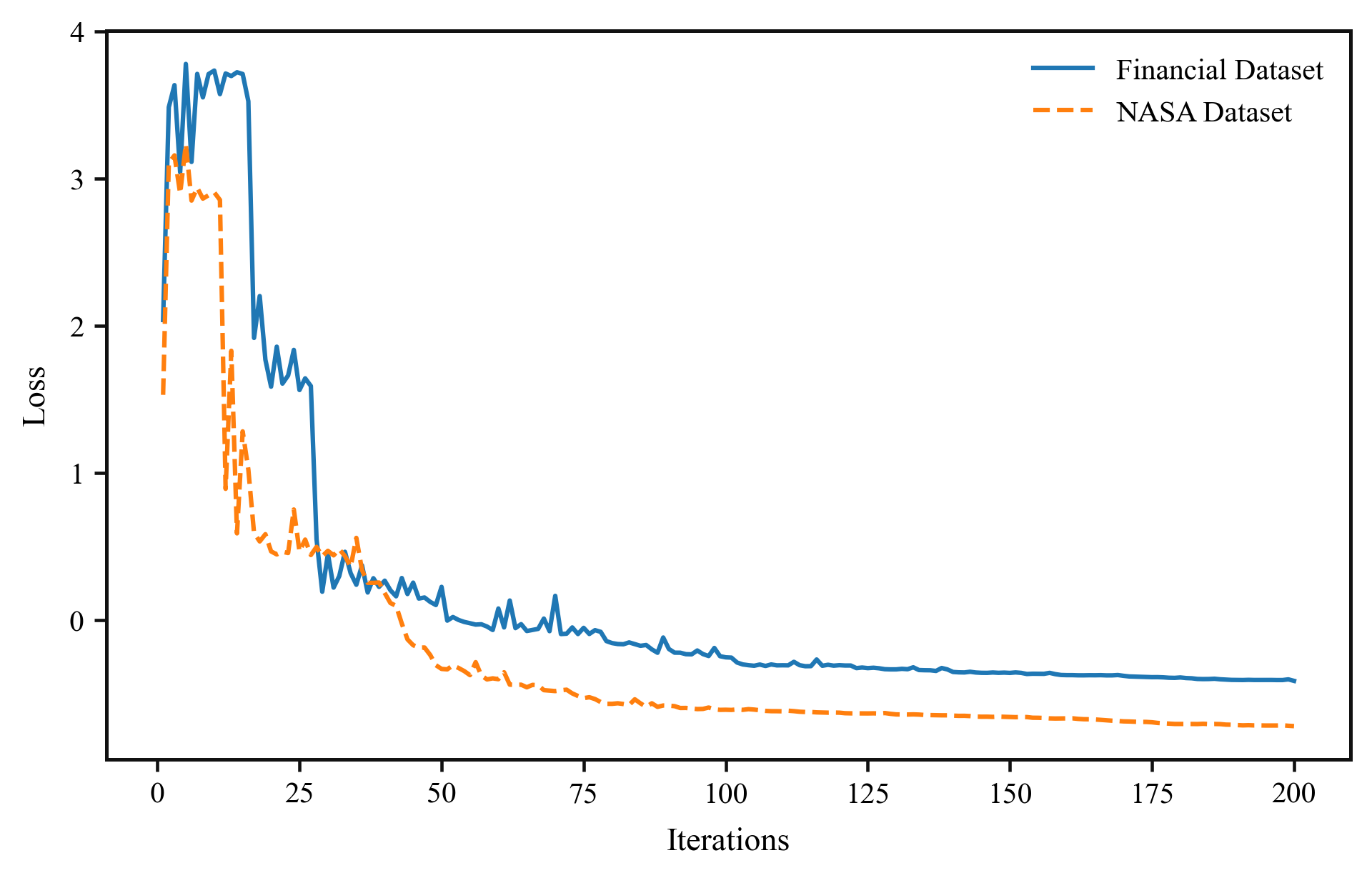}
    \caption{Iteration loss curve of the CQH-SVR model. The loss is evaluated according to Eq.~\eqref{eq:svr_loss} during the optimization, starting from the initial point $\alpha=0$.}
    \label{fig:8}
\end{figure}

For each of the Financial and NASA datasets, 32 samples are randomly selected from the respective training set, and 40 samples are used for testing. The selected training samples are used to construct the kernel matrix, which is then incorporated into the quantum computing and classical optimization framework of LS-SVR. The iteration-loss curve of the Lagrange multiplier $\alpha$ is shown in Fig.~\ref{fig:8}, and the experimental results are presented in Table~\ref{tab:kernel_performance4} and Table~\ref{tab:kernel_performance5}.

From Table~\ref{tab:kernel_performance4} and Table~\ref{tab:kernel_performance5}, it can be observed that on the financial dataset, the proposed CQH-SVR model achieves an RMSE of 0.135 and an MAE of 0.118. In comparison, the best-performing classical kernel, the RBF kernel, attains an RMSE of 0.113 and an MAE of 0.083, indicating that the CQH-SVR model still has a certain performance gap relative to the RBF kernel. Nevertheless, the CQH-SVR model exhibits comparable predictive accuracy to the classical Poly kernel, highlighting its potential advantage on this dataset. On the NASA dataset, the CQH-SVR model achieves an RMSE of 0.155 and an MAE of 0.134, whereas the Linear kernel, which is the best-performing among the classical kernel models, achieves an RMSE of 0.169 and an MAE of 0.145. These results further demonstrate the effectiveness and robustness of the CQH-SVR model across different datasets.

\begin{table}[!t]
\centering
\caption{Simulation experiment on the financial dataset, with 32 samples for training and 40 samples for testing: average RMSE and MAE achieved by the classical kernel of LS-SVR and the quantum kernel of CQH-SVR.}
\label{tab:kernel_performance4}

\renewcommand{\arraystretch}{1.2}
\setlength{\tabcolsep}{6pt}

\begin{tabular*}{\textwidth}{@{\extracolsep{\fill}}l l c c}
\toprule
\textbf{Model} & \textbf{Kernel} & \textbf{RMSE} & \textbf{MAE} \\
\midrule

\multirow{3}{*}{Classical kernel} 
& RBF    & 0.113 & 0.083 \\
& Poly   & 0.131 & 0.101 \\
& Linear & 0.161 & 0.128 \\

\addlinespace

Quantum kernel 
& CQH-SVR & 0.135 & 0.118 \\

\bottomrule
\end{tabular*}
\end{table}

\begin{table}[!t]
\centering
\caption{Simulation experiment on the NASA dataset, with 32 samples for training and 40 samples for testing: average RMSE and MAE achieved by the classical kernel of LS-SVR and the quantum kernel of CQH-SVR.}
\label{tab:kernel_performance5}

\renewcommand{\arraystretch}{1.2}
\setlength{\tabcolsep}{6pt}

\begin{tabular*}{\textwidth}{@{\extracolsep{\fill}}l l c c}
\toprule
\textbf{Model} & \textbf{Kernel} & \textbf{RMSE} & \textbf{MAE} \\
\midrule

\multirow{3}{*}{Classical kernel} 
& RBF    & 0.180 & 0.147 \\
& Poly   & 0.175 & 0.142 \\
& Linear & 0.169 & 0.145 \\

\addlinespace

Quantum kernel 
& CQH-SVR & 0.155 & 0.134 \\

\bottomrule
\end{tabular*}
\end{table}

\subsection{Experimental Results Analysis and Discussion}

In the experiments of this paper, the feature map of the trainable quantum kernel adopts an architecture where rotating quantum gate layers and entangled quantum gate layers are nested. For the same problem, using a structure with fewer layers may lead to insufficient nonlinear expression ability, resulting in model underfitting; while using a structure with more layers may make the parameter optimization space too large, and the optimization difficulty increases exponentially, thereby increasing the risk of model overfitting. Compared with the untrained quantum feature map, the trained quantum feature map can significantly improve the generalization ability of the model, but too many layers may indirectly weaken this ability. Therefore, it is particularly crucial to select an appropriate number of layers for different problems. With the increase of training sample size, the number of layers of the quantum feature map should also be increased accordingly to fully extract and utilize rich sample information. On the other hand, fine-tuning the hyperparameters (such as $g$) in the quantum model can further enhance the generalization performance of the quantum model.

The CQH-SVR model proposed in this paper combines the advantages of the quantum kernel method and the variational method, enabling the model to effectively learn the nonlinear regression mapping mechanism of two types of real-world datasets in the quantum state space. Since the quantum state itself is subject to normalization constraints, this paper adopts the classical mean square error (MSE) as the loss function to ensure that the scale of the Lagrange multiplier vector can be correctly recovered during the training process. Therefore, it is particularly necessary to perform appropriate preprocessing (such as standardization or normalization) on the data before model training. Such operations can avoid the adverse impact of excessive differences in the order of magnitude of different features on model training, and further improve the convergence stability and prediction performance of the model in the quantum state space.

\section{Conclusion}
\label{sec:Conclusion}
This paper proposes a quantum regression loss (QRL) function for optimizing quantum kernel parameters, providing a new idea for fully exerting the expressive ability of quantum feature maps in the high-dimensional Hilbert space. Taking the similarity structure between labels as the optimization objective, this loss function induces the quantum feature map to reconstruct the structural relationship of labels in the quantum feature space, enabling new samples to present distribution characteristics that are easier to characterize by linear regressors in the exponential-dimensional quantum feature space, thereby significantly improving the fitting ability of the model. Based on this, this paper further applies the quantum regression loss to train the parameter-tunable quantum feature map and proposes a classical-quantum hybrid support vector regression (CQH-SVR) algorithm, which exhibits robust and effective prediction performance in regression tasks.

Subsequently, the proposed QRL + SVR model and QRL + CQH-SVR model are evaluated on three real-world datasets. The experimental results show that the QRL + SVR model outperforms classical kernel-based SVR models across all three datasets, while the QRL + CQH-SVR model maintains a comparable level of overall prediction accuracy to classical kernel methods and achieves better prediction performance on some datasets. These results indicate that the proposed quantum kernel optimization mechanism can effectively improve the feature representation capability, providing a promising quantum modeling framework for regression tasks. At the same time, this framework shows a certain degree of scalability. In the future, further research can be conducted on its performance on larger-scale datasets and more complex regression tasks.

In this study, we verified the effectiveness of the proposed models based on Qiskit's Statevector simulator. It should be noted that the simulator does not consider the noise and decoherence that are prevalent in NISQ (Noisy Intermediate-Scale Quantum) devices, which may affect the performance of the models on real quantum hardware. Therefore, future research will focus on evaluating the performance of the models in actual NISQ devices and exploring ways to mitigate the impact of noise and statistical fluctuations. In addition, the application of quantum annealing in regression and optimization tasks is gradually emerging, providing another feasible implementation path for support vector regression (SVR).

\section*{Acknowledgments}

This work is being supported by the following: the National Natural Science Foundation of China (NSFC) under Grants 11761073, 12075159 and 12171044.

\end{document}